%% file: main.tex
\pdfoutput=1
\documentclass[letterpaper]{article} %
\usepackage{aaai2027}  %
\nocopyright %
\usepackage[hyphens]{url}  %
\usepackage{graphicx} %
\usepackage{natbib}  %
\usepackage{caption} %
\usepackage{algorithm}
\usepackage{algorithmic}

\usepackage{booktabs}
\usepackage{array}

\title{Beyond Competence: On the Delegability of Expert Work to AI Agents\\A Study in Clinical Research}
\author{
    Yao Wang\textsuperscript{\rm 1,\rm 2},
    Bingkun Zhao\textsuperscript{\rm 1},
    Jun Yan\textsuperscript{\rm 1}
}
\affiliations{
    \textsuperscript{\rm 1}Hong Kong Institute of AI for Science (HKAI-sci), City University of Hong Kong\\
    \textsuperscript{\rm 2}Department of Automation, Tsinghua University\\
    ywan75@cityu.edu.hk, bingkzhao2@cityu.edu.hk, yan.jun@cityu.edu.hk\\[1.2em]
    \includegraphics[width=0.92\textwidth]{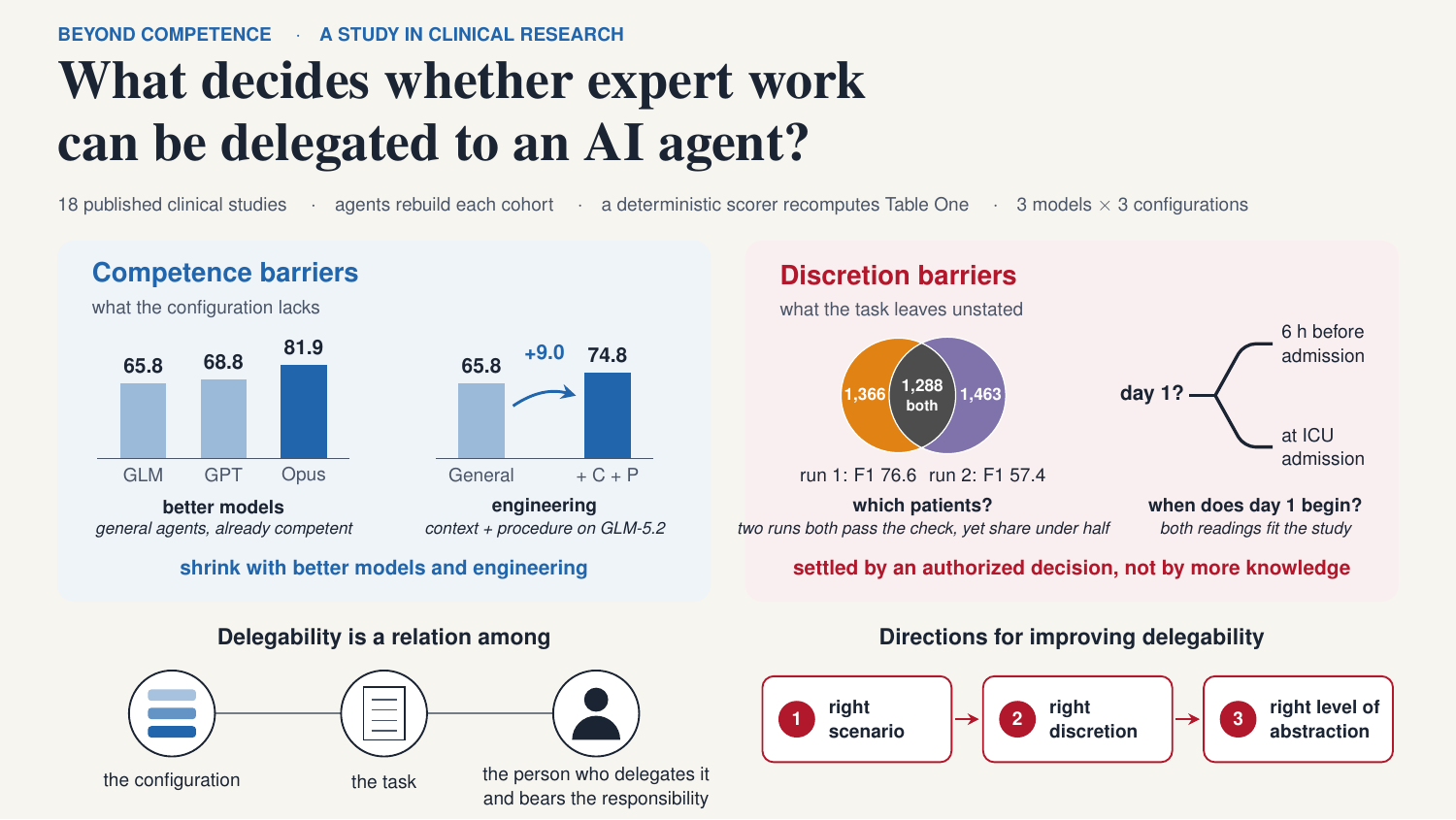}
}

\begin{document}

\maketitle

\begin{abstract}
\input{sections/00_abstract}
\end{abstract}

\input{sections/01_introduction}
\input{sections/02_related_work}
\input{sections/03_delegability}
\input{sections/04_experimental_setting}

\input{sections/05_results}
\input{sections/06_discussion}
\input{sections/07_conclusion}

\bibliography{references}

\appendix
\raggedbottom  %
\newcommand{\SuppEntry}[2]{\ref{#1} & #2 & \pageref{#1} \\}
\newcommand{\SupplementTitle}{%
  {\centering\Large\bfseries Supplementary Material\par}\vspace{1em}
  {\centering\small
  \begin{tabular}{@{}l@{\hspace{0.8em}}p{0.5\textwidth}@{\hspace{1em}}r@{}}
  \multicolumn{3}{@{}l}{\textbf{Contents}} \\[2pt]
  \SuppEntry{app:primer}{A Primer: Cohorts and Table One}
  \SuppEntry{app:thresholds}{Acceptance Thresholds}
  \SuppEntry{app:suite}{Composition of the Benchmark}
  \SuppEntry{app:contrasts}{Pairwise Contrasts}
  \SuppEntry{app:perstudy}{Per-Study Scores}
  \SuppEntry{app:verdicts}{Analysis of the Verdicts and Cohorts}
  \SuppEntry{app:locus}{Where a Run Is Lost}
  \SuppEntry{app:procedure}{The Procedure in Detail}
  \SuppEntry{app:prompts}{Prompts}
  \SuppEntry{app:artifacts}{Code and Data}
  \end{tabular}\par}\vspace{1.5em}}
\setcounter{table}{0}
\setcounter{figure}{0}
\renewcommand{\thetable}{S\arabic{table}}
\renewcommand{\thefigure}{S\arabic{figure}}
\input{sections/A_primer}
\input{sections/A0_thresholds}
\input{sections/A1_test_suite}
\input{sections/A2_contrasts}
\input{sections/A5_per_study}
\input{sections/A8_verdicts}
\input{sections/A3_locus}
\input{sections/A6_procedure}
\input{sections/A7_prompts}
\input{sections/A4_artifacts}

\end{document}

%% file: sections/00_abstract.tex
AI agents can now perform much of the work that once required domain expertise,
but being able to perform a task does not make it delegable. We ask what
determines whether expert work can be delegated to an agent. Our hypothesis is
that competence alone does not decide it: a task can also leave open decisions
that its information does not settle. We treat competence as a property of the
agent's configuration, which has three levers: the model's weights, the context
it is given, and the procedure it must follow. We call what a configuration
lacks a competence barrier, and a decision the task leaves open, where every
alternative fits what it states, a discretion barrier. We test this on a
benchmark of expert work with a measurable outcome: agents rebuild the patient
cohort of a published clinical study from a raw electronic health record
database, and a deterministic scorer recomputes the study's
baseline-characteristics table from the rows they submit. Three base models each
run as a general-purpose agent, with practitioner-written context, and with an
enforced procedure on top. General-purpose agents are already substantially
competent, and better models and engineering lower the competence barriers that
remain, though whether context and procedure help or hurt depends on the model.
What remains belongs to the task rather than to the agent: whether a published
value is reproduced depends far more on which value it is than on the
configuration, and runs diverge where a study admits more than one reading.
Such choices are settled not by more knowledge or skill but by an authorized
decision: delegability is a relation among the agent's configuration, the task,
and the person who delegates it and bears the responsibility. This suggests that
improving it rests on the right scenario, the right discretion, and the right
level of abstraction.

%% file: sections/01_introduction.tex
\section{Introduction}
\label{sec:intro}

AI agents now carry out work that until recently required considerable domain
expertise. They plan an analysis, write and run the code for it, and iterate on
the results over sessions that last hours, with an expert directing the work
rather than doing it \citep{anthropic2026expertise, anthropic2026claudescience}.
This raises the prospect of delegating expert work to general-purpose agents:
the expert sets the task, and the agent carries it out.

Being able to perform a task, however, does not make it delegable. A
large-scale observational study of agentic coding finds that the domain
expertise of the person directing the agent is what most reliably separates
sessions that succeed from sessions that do not \citep{anthropic2026expertise}.
Yet the models underneath already hold the relevant domain knowledge in
abundance. Something more than what the model knows decides whether the work
can be handed over. This paper asks what that is: what determines whether expert work
can be delegated to an AI agent? We measure delegability as the outcome of
delegating a task under controlled changes to the agent's configuration: its
model, the context it is given, and the procedure it is required to follow.

\begin{figure}[t]
\centering
\includegraphics{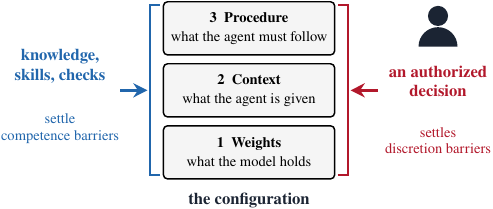}
\caption{The configuration's three levers, and what settles each kind of
barrier. Knowledge, skills and checks, carried by a lever, settle competence
barriers. A discretion barrier is settled only by a decision from the person
who delegates the task and bears the responsibility; a lever can then carry
that decision.}
\label{fig:framework}
\end{figure}

\begin{figure*}[t]
\centering
\includegraphics{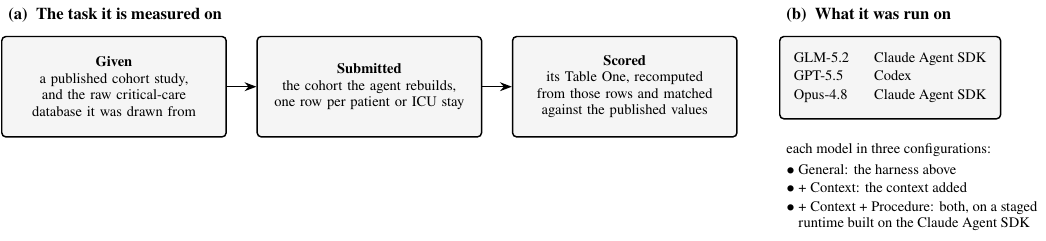}
\caption{\emph{(a)} The task: the agent selects the patients a study describes
in prose (its cohort), and the study's own Table One, the table summarizing
those patients' baseline characteristics, recomputed from the rows it submits,
decides the score. ICU: intensive care unit. \emph{(b)} The models, the harness
each runs under, and the three configurations of each model.}
\label{fig:task}
\end{figure*}

Our hypothesis is that competence alone does not decide whether a task is
delegable. Finishing a task can also require decisions that its information
leaves open, and settling them takes discretion rather than more competence.
By competence we mean what the model and what is built around it can do
together. We divide what is built around the model into two layers: the
context supplied with the task and the procedure the agent must follow. The
model's weights, the context and the procedure are the three levers of a
configuration, and they are what our experiment controls.
Figure~\ref{fig:framework} draws the three levers, and what each kind of
barrier needs them to carry.

Testing this requires expert work whose outcome can be checked quantitatively,
and reproducing a published clinical study provides it. Working from a raw
electronic health record database, the reproduction draws on domain knowledge,
technical skill and expert judgment at once. The agent is asked to rebuild the
study's cohort of patients and to extract, for each patient, the variables the
study reports. From the rows it submits, a deterministic scorer recomputes the
study's Table One,\footnote{``Table One'' is clinical research's conventional name for the
table of baseline characteristics a study reports first. We use it throughout
for the table belonging to a study in our benchmark; a numbered table is always
one of this paper's own. Appendix~\ref{app:primer} explains cohorts and Table One
for readers outside clinical research.} a summary of the patients' baseline characteristics,
and compares the recomputed values with the published ones
(Figure~\ref{fig:task}(a)). Neither a language model nor an expert takes part
in that comparison.

To test what the levers contribute to competence, we change the model and, with
the model held fixed, add context and then procedure. The context is a curated
handbook of the database's conventions, skill packages for the stages of the
work, and a public repository of validated query code. The procedure splits the
work into staged agent sessions, gives each stage written rules, and enforces
one gate that sends a cohort back when its size, age or sex distribution misses
the published values.

We run three base models, GLM-5.2, GPT-5.5 and Opus-4.8, each in three nested
configurations (Figure~\ref{fig:task}(b)). In the first, \emph{General}, a
general-purpose agent harness (the software that runs a model in a loop with
tools, such as Codex) works from the study materials alone. In the second,
\emph{+ Context}, the same harness also receives the context. In the third,
\emph{+ Context + Procedure}, the procedure is added as well. Within a model,
the three configurations separate what the context is worth from what the procedure adds
on top of it.

Our findings point to two kinds of barrier. Competence barriers matter for
delegating expert work, and better models and targeted engineering of the
context and procedure around a model can lower them. Discretion barriers are of
a different kind: where the task's information does not determine the choice,
no knowledge, skill or check settles it; only a decision by someone with the
authority to make it does, which the model, context or procedure can then
carry. Exercising discretion in consequential work involves
evaluating the alternatives, but also the authority to commit to one and the
responsibility for what follows. Delegating it therefore raises questions that
go beyond what the agent can do.

Knowing which kind of barrier a task presents tells a builder where engineering
will pay off and where a person with the authority to decide has to remain.
From these findings we infer that, as better models keep supplying
competence, the larger gain in delegability lies in three things: the right scenario, in which open decisions are few or
fixed in advance; the right discretion, the decisions that change the result;
and the right level of abstraction at which to ask them
(Section~\ref{sec:conclusion}).

This paper makes two contributions:
\begin{itemize}
\item a \textbf{benchmark of expert work with a measurable outcome}, released
  as the Clinical Study Reproduction Benchmark\footnote{Code:
  \url{https://github.com/HKAI-Sci/clinical-study-reproduction-benchmark}; data:
  \url{https://huggingface.co/datasets/HKAI-Sci/clinical-study-reproduction-benchmark}.
  Appendix~\ref{app:artifacts} describes the release.}:
  reproducing published clinical studies from a raw database, scored by
  recomputing each study's Table One with no language model or expert in the
  comparison (Section~\ref{sec:setting});
\item an \textbf{evidence-based account of delegability} with two kinds of
  barrier: competence barriers, which better models and engineering of the
  context and procedure can lower, and discretion barriers, which arise where
  the task's information leaves a choice open and which only an authorized
  decision settles
  (Sections~\ref{sec:delegability} and~\ref{sec:findings}).
\end{itemize}

%% file: sections/02_related_work.tex
\section{Related Work}
\label{sec:related}

\paragraph{Delegation and oversight.}
Recent work separates what an agent can do from what it should be handed.
In usage data, the expertise of the person directing a coding agent still
predicts whether a session succeeds \citep{anthropic2026expertise}.
Anthropic's measurement of agent autonomy describes autonomy as a
characteristic of a deployment rather than a fixed property of a model
\citep{anthropic2026autonomy}. \citet{tomasev2026delegation} define delegation as transferring authority,
responsibility and accountability along with a task, and
\citet{feng2025autonomylevels} treat an agent's level of autonomy as a design
decision separate from its capability. \citet{shao2025workbank} survey, task by
task, how much human involvement workers want, and
\citet{armesto2026closuregaps} describe open-world agents as acting while the
conditions for valid action remain underspecified at run time. Closest in
vocabulary, \citet{espinal2026delegationdivide} build an index of delegability by
having language models rate occupational tasks against a rubric. These works
rate, survey or theorise delegability. We measure it on expert work with a
checkable outcome: we vary the agent's configuration and observe whether it
delivers an acceptable result without a decision from the person who assigned
the task (Section~\ref{sec:delegability}).

\paragraph{Reproduction as a verifiable objective.}
Reproducing published research gives agent work an externally decidable
target: the values a paper reports stand in for an oracle. Most such benchmarks
hand the agent a study population that is already settled and score something
downstream of it. CORE-Bench supplies the original authors' code, so it
measures execution rather than analysis design \citep{siegel2025corebench}.
Others grade with a language model \citep{nguyen2026replicatorbench,
zhu2025healthflow}, and an audit of ten agentic benchmarks counts unvalidated
language-model judges among the threats to their validity
\citep{zhu2025rigorousbench}. PaperBench resolves underspecified papers with an
addendum of clarifications from their original authors
\citep{starace2025paperbench}, that is, by asking the person entitled to
decide. Nearest to our work, RWE-bench evaluates agents on observational studies
over the same database \citep{li2026rwebench}. It draws its targets from study
abstracts and scores the direction and significance of effects; for descriptive
statistics it finds effective metrics lacking and scores only part of them, by
multiple choice. In an exploratory study of agents reproducing Alzheimer's
research, agents selected patients from what the data made available rather
than by the paper's stated criteria \citep{dobbins2025alzheimers}. In a
clinical study's Table One the study population is itself the published object,
so the cohort an agent builds is what is scored. Our benchmark
recomputes every published characteristic from the rows the agent submits and
compares it with the peer-reviewed value, with neither a language model nor an
expert in the comparison. To the best of our knowledge, no prior benchmark
scores a clinical reproduction this way.

\paragraph{Context, procedure and open choices.}
Much recent progress in agents comes from outside the weights: curated context,
packaged Agent Skills and harness design \citep{anthropic2025contexteng,
anthropic2025agentskills, anthropic2026harnessdesign}.
\citet{zhou2026externalization} review this shift and propose swapping the model
beneath a fixed harness as a direct test of how much capability lives outside
the weights. Where such swaps have been measured, the gain depends on the model.
Curated Skills lower SkillsBench's pass rate on 13 of its 87 tasks, with the
smallest or negative gains where models already have strong priors
\citep{li2026skillsbench}, and changing the harness can cause more variation
than changing the model and can reverse model rankings
\citep{zhang2026harnessdisclosure}. We ask the same question of expert work,
with context and procedure written by a domain practitioner.

What a task leaves open is another matter. AI analysts given one published
specification disagree in effect sizes and conclusions, and the disagreement
traces to identifiable choices in preprocessing, model specification and
inference \citep{bertran2026manyaianalysts}. Most such divergent analyses pass
independent methodological review \citep{miao2026forkingpaths}. Agents also
seldom ask about an underspecified instruction unless prompted to, and recover
much of the lost performance when they do \citep{vijayvargiya2026ambigswe}.
These open choices are where discretion enters delegation.

%% file: sections/03_delegability.tex
\section{Problem Definition}
\label{sec:delegability}

\paragraph{Configuration.} A task is delegated to a configuration, never to a
model alone. A configuration has three parts: the \emph{weights} of the model,
the \emph{context} the agent is given when the task is assigned, and the
\emph{procedure} the agent must follow while it works. We call the context
and the procedure, the two parts built around the model, its \emph{layers}.

\paragraph{Delegable.} A task is \emph{delegable} to a configuration when the
configuration delivers a result that meets the task's acceptance criterion
without a decision at runtime from the person who assigned the task. We observe
the criterion in two parts: \emph{delivery}, whether a result the criterion
accepts is returned at all, and \emph{fidelity}, how closely that result
matches its target.

\paragraph{Competence.} What a configuration can do is its
\emph{competence}. Weights, context and procedure are the three \emph{levers}
that produce it.

\paragraph{Competence barrier.} A shortfall that knowledge, skills or checks
remove, through some lever, ahead of time and with no person present when the
task runs.

\paragraph{Discretion barrier.} A decision is \emph{discretionary} when every
alternative is consistent with everything the task states, so that the right
one depends on what the person who set the task intended and never wrote down.
The definition refers to the task's inputs, not to how any agent performs.

\paragraph{Telling them apart.} One question separates the two barriers: does
any fact, about the domain, the data or the method, rule out all but one
alternative? If it does, some configuration can learn that fact, and the
barrier is one of competence. If it does not, knowledge, skills and checks
cannot settle it: a stronger model can weigh the alternatives better, but it
cannot recover an intention that was never stated. Only a decision by the
person with authority settles it, and any lever can then carry that
decision.

\paragraph{Example.} One study in our benchmark reports laboratory values from
each patient's first day in the intensive care unit (ICU). To reproduce them, a
run must know where the database keeps these values and how to attach them to
the right ICU stay. A configuration that lacks this knowledge faces a
competence barrier, which context or a stronger model can remove. The study
does not say, however, when the first day begins: six hours before ICU
admission, as in the table the database ships, or at admission. Both readings
are consistent with everything the study states, so the choice is
discretionary (Figure~\ref{fig:ladder}).

\begin{table}[t]
\centering
\small
\setlength{\tabcolsep}{3pt}
\begin{tabular}{@{}>{\raggedright\arraybackslash}p{0.2\columnwidth}
                >{\raggedright\arraybackslash}p{0.37\columnwidth}
                >{\raggedright\arraybackslash}p{0.37\columnwidth}@{}}
\toprule
& Competence barrier & Discretion barrier \\
\midrule
Source & what the configuration lacks & what the task leaves unstated \\
\addlinespace
Settled by & knowledge, skills or checks, carried by a lever & an authorized decision, carried by a lever \\
\addlinespace
How we probe it & change the model; with the model fixed, add context, then
procedure & check decisions against the definition; look for failures tied to
the value, shared across configurations and unstable across runs \\
\addlinespace
Reported in & Sections~\ref{sec:competence} and~\ref{sec:layers} &
Section~\ref{sec:discretion} \\
\bottomrule
\end{tabular}
\caption{The two kinds of barrier, and how the experiments probe each.}
\label{tab:barriers}
\end{table}

\paragraph{Questions.} The experiments answer three questions
(Table~\ref{tab:barriers}):
\begin{itemize}
\item \textbf{RQ1.} How competent are general-purpose configurations at expert
  work, with neither context nor procedure added?
  (Section~\ref{sec:competence})
\item \textbf{RQ2.} How do context and procedure change competence, and does
  their effect depend on the model? (Section~\ref{sec:layers})
\item \textbf{RQ3.} Do the failures that remain behave as discretion barriers
  would? (Section~\ref{sec:discretion})
\end{itemize}

%% file: sections/04_experimental_setting.tex
\section{Experimental Setting}
\label{sec:setting}

\subsection{The Task}

Each task in our benchmark is one published retrospective cohort study carried
out on MIMIC-IV, a de-identified critical-care electronic health record database
covering 364,627 patients and 94,458 intensive care unit (ICU) stays (v3.1) \citep{johnson2023mimiciv}.
The agent receives the study, meaning its text and its figures and tables as
extracted from the PDF, together with a description of the database. It is asked
to rebuild the study's analytic cohort: a table with one row per patient or ICU
stay, carrying as columns the characteristics that the study's Table One
reports.

Doing so takes knowing what a diagnosis code covers or how a severity score is
defined, and querying a large relational database correctly. Most of the work,
however, lies in decisions that the study's prose leaves to the reader.
Which admissions qualify? How is an exposure index, a score the study computes
for each patient from raw laboratory values, actually calculated? From which time window is a value drawn, and what happens to a patient
whose value is missing? A published methods section settles few of these
questions. Settling them is the work a reproducing analyst is expected to do.

\subsection{Scoring}

The submitted cohort is the only thing scored. For each characteristic in the
published Table One, the scorer recomputes the value from the submitted rows and
compares it with the published value. Nothing the agent says about its own work
enters the score, and repeating the published numbers earns nothing, so the
agent can be shown the published table.

Scoring has two stages, which correspond to delivery and fidelity
(Section~\ref{sec:delegability}). Stage~1 measures \emph{delivery}. It asks only
whether the submitted rows are plausibly the study's patients, using three
quantities every study reports: the size of the cohort and its age and sex
distributions. A submission that misses any of them by a wide margin (10\% or more on cohort size) has not rebuilt the study population, and its score is set
to zero. A run that submits no cohort also scores zero and still counts toward
the mean, so declining to submit costs as much as submitting a cohort that
fails the check.

Stage~2 measures \emph{fidelity}, on submissions that pass Stage~1. It scores the
whole-cohort column of the published table. Each submitted distribution is
compared with the published one on a scale-free effect size and a
relative-error floor, and on dispersion when the study reports it. A value
counts as correct only if it passes every check that applies; Appendix~\ref{app:thresholds}
lists every cutoff. When a submission returns a value for every
published characteristic, precision equals recall, so we report F1 over those
values throughout, on a scale of 0 to 100. A configuration's score is the mean
over the eighteen studies of its mean over three runs.

The published values themselves were extracted from each paper by a language
model once, audited, and frozen before any run. The comparison is then
mechanical. The expected column names are fixed in advance and identical for
every configuration, so matching a submitted column to a published characteristic
is a lookup, and neither a model nor a person judges a submission.

\subsection{The Benchmark}

Eighteen studies make up the benchmark, which we release as the Clinical Study
Reproduction Benchmark; Appendix~\ref{app:suite} lists them. Candidates were
screened before any configuration was run, without reference to any score, by one
question: is the published cohort reachable from the method the paper itself
states? The screen therefore removes studies whose own description does not
reach their own numbers. Appendix~\ref{app:suite} records the one study kept
despite failing it.

Two properties of the benchmark bear on difficulty. Ten studies group their patients
by quantiles of a derived exposure index and report each group in Table One, so
the agent has to compute that index even though only the whole-cohort column is
scored. And the larger the table, the more places a single error in
the cohort can show up.

\subsection{Configurations}

\begin{figure*}[t]
\centering
\includegraphics{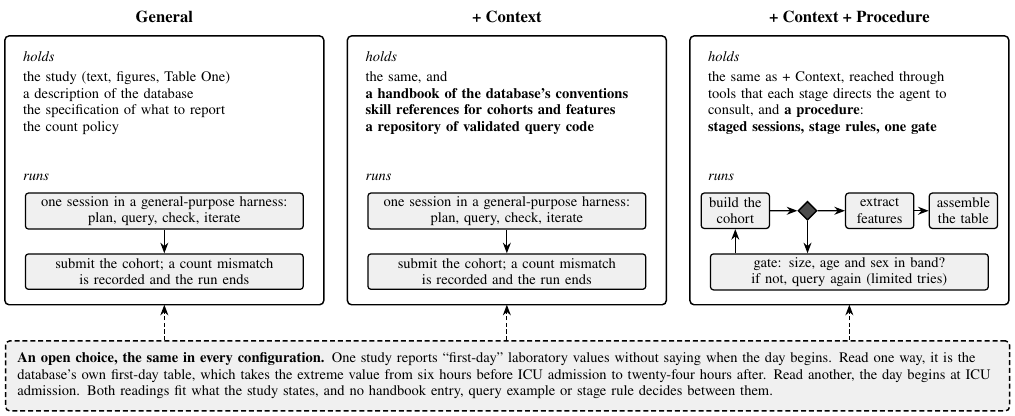}
\caption{The three configurations of each model. Every configuration receives the same study
materials and the same specification of what to report. \emph{+ Context} adds
curated domain material to a general-purpose agent. \emph{+ Context +
Procedure} also splits the work into staged sessions and enforces one gate,
which sends a cohort back when its size, age or sex misses the study's. The band
across the bottom shows one decision from our benchmark that the study leaves
open; it reaches every configuration in the same form, and nothing any configuration
adds settles it.}
\label{fig:ladder}
\end{figure*}

Three base models, GLM-5.2, GPT-5.5 and Opus-4.8
\citep{zai2026glm52, openai2026gpt55, anthropic2026opus48}, each run in three
nested configurations, nine in all (Figure~\ref{fig:ladder}).
Each study is run
three times per configuration against the same database snapshot. Each model therefore contributes two comparisons in which it is held
fixed: what the context is worth on its own, and what the procedure adds once
the context is present.

\paragraph{General.} The agent works inside a general-purpose coding-agent
harness: Codex for GPT-5.5, and the Claude Agent SDK for GLM-5.2 and Opus-4.8
\citep{openai2026codex, anthropic2026claudecode}. Such a harness supplies its own
planning, tool use and iteration, so this configuration is a strongly scaffolded
agent, not a bare model. We evaluate each model and its harness as one system,
because both shape long, multi-step work \citep{zhang2026harnessdisclosure}.
GPT-5.5 and Opus-4.8 run in their own vendors' harnesses, and GLM-5.2 in the
Claude Agent SDK, the more established of the harnesses open to it. Comparisons
across models therefore also compare harnesses; the contrasts in
Section~\ref{sec:layers} hold the model fixed. The agent receives the study materials, the database
description, the reporting specification (the compiled list of what to report
and in which columns), and a count policy:
if its cohort size misses the published one, it should record the mismatch
rather than tune its criteria to close it.

\paragraph{+ Context.} The same harness and the same inputs, plus curated
domain material staged as files: a handbook of the database's conventions, the
reference libraries of two skill packages written for building cohorts and
features, and a snapshot of a public repository of validated query code for this
database \citep{johnson2018mimiccode}.

\paragraph{+ Context + Procedure.} This configuration keeps the same material and
adds a procedure. The material is now reached through tools, and each stage's
instructions tell the agent to consult them before writing a query. The procedure splits the reproduction into
three steps, each run as its own agent session that passes its result to the
next: build the cohort, extract the features, and assemble the table.
Each step carries written rules. The cohort step, for example, must declare,
before its first query, what one row stands for (a patient, a hospital
admission or an ICU stay) and which of a patient's admissions or stays count. Appendix~\ref{app:procedure} gives each step's
rules, and Appendix~\ref{app:prompts} the prompts we wrote, in full.

One boundary is enforced rather than stated. After the agent builds the cohort,
the procedure recomputes its size and its age and sex distributions directly
from the rows, never from what the agent reports. It then checks them against
the study's published values on the same Stage~1 thresholds the scorer uses. A cohort outside
the band is sent back to be queried again, within a fixed budget of attempts.
When the budget runs out, the run submits nothing rather than a cohort it could
not bring into band. The gate thus certifies a count and two distributions, not
that the cohort is the study's. Every configuration is told the same count policy;
under the procedure, the gate also refuses a recorded mismatch and sends the run
back.

With the procedure added, all three models run on the same staged runtime,
built on the Claude Agent SDK. For GLM-5.2 and Opus-4.8 the harness is therefore the
same in all three configurations. For GPT-5.5 the procedure contrast also changes the
harness, from Codex to the staged runtime.

Reasoning effort is each harness's default, except in the GPT-5.5 General runs,
which set it explicitly to medium.

%% file: sections/05_results.tex
\section{Findings}
\label{sec:findings}

We answer the three questions of Section~\ref{sec:delegability} in turn: what
the models achieve with nothing added (RQ1), what context and procedure change
(RQ2), and what no configuration settles (RQ3).

\begin{table*}[t]
\centering
\small
\begin{tabular}{llrrcrc}
\toprule
& & & \multicolumn{2}{c}{Effect of this layer} &
\multicolumn{2}{c}{Both layers} \\
\cmidrule(lr){4-5} \cmidrule(l){6-7}
Model & Configuration & F1 & Gap & 95\% CI & Gap & 95\% CI \\
\midrule
GLM-5.2 & General & 65.8 & & & & \\
        & + Context & 45.2 & $-20.6$ & $[-31.8, -11.5]$ & & \\
        & + Context + Procedure & 74.8 & $+29.6$ & $[18.8, 41.6]$
                                & $+9.0$ & $[2.0, 16.9]$ \\
\addlinespace
GPT-5.5 & General & 68.8 & & & & \\
        & + Context & 79.2 & $+10.4$ & $[5.5, 16.3]$ & & \\
        & + Context + Procedure & 69.4 & $-9.7$ & $[-15.1, -5.1]$
                                & $+0.7$ & $[-6.3, 8.4]$ \\
\addlinespace
Opus-4.8 & General & 81.9 & & & & \\
         & + Context & 78.8 & $-3.0$ & $[-8.8, 0.9]$ & & \\
         & + Context + Procedure & 71.5 & $-7.4$ & $[-14.5, -0.7]$
                                 & $-10.4$ & $[-17.1, -4.4]$ \\
\bottomrule
\end{tabular}
\caption{Mean F1 over studies for each of the nine configurations. A submission
whose cohort misses the study's published size, age or sex scores zero.
\emph{Effect of this layer} is each row minus the row above it: the second row
of a block is what the context is worth on its own, and the third is what the
procedure adds once the context is present. \emph{Both layers} is the third row
minus the first. Intervals come from resampling studies. Models are ordered by
their General score. Contrasts across models are in
Appendix~\ref{app:contrasts}.}
\label{tab:layers}
\end{table*}

\begin{table*}[t]
\centering
\small
\begin{tabular}{llrrrrrc}
\toprule
& & \multicolumn{3}{c}{Delivery: cohort failures} &
\multicolumn{3}{c}{Fidelity: on cohorts in band} \\
\cmidrule(lr){3-5} \cmidrule(l){6-8}
Model & Configuration & first & saved & final & F1 & Gap & 95\% CI \\
\midrule
GLM-5.2 & General & 8 & n/a & 8 & 75.4 & & \\
        & + Context & 20 & n/a & 20 & 69.1 & $-5.7$ & $[-9.9, -1.7]$ \\
        & + Context + Procedure & 17 & 17 & 0 & 74.8 & $+4.7$ & $[0.6, 10.0]$ \\
\addlinespace
GPT-5.5 & General & 1 & n/a & 1 & 69.6 & & \\
        & + Context & 0 & n/a & 0 & 79.2 & $+9.5$ & $[5.4, 14.2]$ \\
        & + Context + Procedure & 30 & 29 & 1 & 70.6 & $-8.6$ & $[-12.5, -4.9]$ \\
\addlinespace
Opus-4.8 & General & 0 & n/a & 0 & 81.9 & & \\
         & + Context & 2 & n/a & 2 & 81.4 & $-0.5$ & $[-2.7, 1.4]$ \\
         & + Context + Procedure & 19 & 15 & 4 & 77.1 & $-4.2$ & $[-8.0, -0.5]$ \\
\bottomrule
\end{tabular}
\caption{The two parts of the score, held apart. Each configuration ran 54 runs.
\emph{Delivery} counts how many runs' \emph{first} cohort missed the band, how
many of those the procedure's gate \emph{saved} by sending the cohort back, and
how many \emph{finally} ended without a cohort in band. Only the procedure can save a run, since only it asks
for a second cohort. \emph{Fidelity} scores the recomputed Table One of the runs
that ended with a cohort in band, so a table is judged only where its cohort passed the
size, age and sex checks. The number of runs behind each mean therefore differs: all 54
for GLM-5.2 with both layers, 34 for the same model with the context alone.
Means are over the eighteen studies, except for GLM-5.2 with the context alone,
whose runs on one study are all out of band. Gaps are paired on the studies
present on both sides.}
\label{tab:stages}
\end{table*}

\begin{figure*}[t]
\centering
\includegraphics{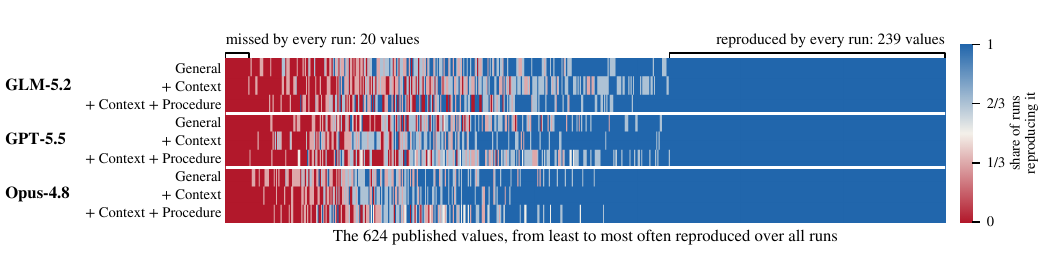}
\caption{Every published value against every configuration. Each column is one
of the 624 published values, ordered from least to most often reproduced over
all runs; each row is a configuration; the colour is the share of that
configuration's runs, usually three, that reproduced the value. Because the
columns are sorted, colour runs from red to blue along every row by
construction; the evidence is down each column, where the nine rows mostly
share one colour: which value is being reproduced matters more than which
configuration reproduces it, and the configurations find the same values
hard. Intermediate colours mark values on
which a configuration's runs disagree.}
\label{fig:verdicts}
\end{figure*}

\subsection{The General Configurations Are Already Competent}
\label{sec:competence}

The General rows of Table~\ref{tab:layers} measure the competence of the General
configurations: each model inside a general-purpose harness, on the study
materials alone, with neither of our layers added. This is the competence of the
weights together with that harness, not of the weights alone. Opus-4.8 scores 81.9, the highest of all nine configurations, and in 54
runs it never submits a cohort outside the band, the Stage~1 check on size, age
and sex (Table~\ref{tab:stages}).
GLM-5.2 and GPT-5.5 score 65.8 and 68.8. Most of GLM-5.2's shortfall is
delivery: eight of its cohorts miss the band and score zero, and on the runs
whose cohort is in band its tables score 75.4. GPT-5.5's one failed delivery is
not a cohort outside the band but a database timeout that left every column
empty.

Without our layers, then, all three configurations reproduce a large part of
the published values, and how large a part differs by model. We state only that ordering
across models, because those comparisons also change the harness. What adding
context and procedure changes is the subject of the next subsection.

\subsection{The Value of Context and Procedure Depends on the Model}
\label{sec:layers}

The last column of Table~\ref{tab:layers} shows a gain, a null result and a
loss. For two of the three models, the combined result hides what the
individual layers do. GPT-5.5's null is a cancellation, not an absence. The context alone is
worth $+10.4$ and the procedure on top of it $-9.7$; both intervals exclude
zero, and their sum cannot be told from nothing. An experiment that compared
only the full configuration with the general agent would have reported no
effect on this model, and would have been wrong about both layers, in opposite
directions. The other two results come from the procedure. GLM-5.2's gain is
what the procedure recovers after a context layer that costs it $-20.6$, the
largest single effect in the matrix. Opus-4.8's loss is clearest once the
procedure is added: its context interval crosses zero, on a nine-to-nine split across
studies.

No ordering of the models organises these effects. In the order of the General
scores, the context layer is worth $-20.6$, $+10.4$ and $-3.0$. Another
explanation is that the layers work best with the model they were developed on.
Both were written and iterated with GLM-5.2 running the procedure, yet the
context's largest harm falls on GLM-5.2 and its largest gain on a model it was
not developed with. Development on GLM-5.2 is consistent with the procedure,
which helps that model and costs the other two, but not with the
context. What remains is model dependence at each layer separately: the same
written expertise changes sign with the model underneath it, and neither the
General score nor the provenance predicts which sign it takes.

Every contrast here holds the model fixed. For GLM-5.2 and Opus-4.8 the harness is also fixed;
for GPT-5.5 the procedure contrast moves the run from Codex to the staged
runtime as well (Section~\ref{sec:setting}).

Where do these gains and losses come from? Table~\ref{tab:stages} separates
the two parts of the score, delivery and fidelity, and they do not move
together. Apart from GPT-5.5's one General failure, a
database timeout, only the procedure improves delivery, and what that is worth depends on the model rather than on the gate. Under the
procedure, every model's first cohort misses the band far more often than the
same model fails under General. On GLM-5.2 every refused run is eventually delivered
inside the band, so eight final failures become none. On Opus-4.8, which never
fails under General, there is nothing to convert, and the same gate ends four of 54
runs with no cohort at all. One gate thus produces both the largest gain in the
matrix and its largest loss. The context, wherever else it moves delivery,
moves it the other way.

The gate changes how the agent reaches the cohort, not only whether a cohort is
accepted. Across the refused runs whose attempts we can recover, the cohort size
moves from a median 48\% away from the published size to 2.9\% away, and every
one lands in band. Six of eighteen cross the published size rather than
approaching it from one side. On one study the first cohort is more than twice
the published size, and the accepted one is 9\% below it. Under the procedure,
the agent arrives at the study's population through the gate rather than
before it.

The effects on fidelity vary, and they stay entangled with delivery: each
configuration also changes how many of its runs qualify for fidelity scoring. GLM-5.2's $+9.0$ in Table~\ref{tab:layers} is credit rather
than content. Among cohorts that pass the size, age and sex
check, its tables score $75.4$ under General and $74.8$ under + Context +
Procedure. What separates the two configurations is that eight General submissions
receive no credit, against none under the procedure. In the reported metric this shows as a floor effect: the
model's worst run of three rises by twenty-five points under the procedure while
its best moves by a tenth of a point, and Opus-4.8's worst run falls by
twenty-one.

The largest gain in table contents anywhere in the matrix is the
context on GPT-5.5, $+9.5$, on 53 and 54 in-band runs, so almost no run leaves
either side of that comparison before it is scored. About four and a half points
of the General side's deficit come from five runs whose columns came back empty
after database timeouts (Appendix~\ref{app:locus}).

In the terms of Section~\ref{sec:delegability}, the procedure acts mainly on
delivery and the context mainly on fidelity, and neither effect carries over
from one model to the next. What the remaining part of each table consists of
is the subject of Section~\ref{sec:discretion}.

\subsection{Discretion}
\label{sec:discretion}

\begin{table}[t]
\centering
\small
\begin{tabular}{lr}
\toprule
Explained by & Share of variance \\
\midrule
Value & 56.0\% \\
Configuration & 1.1\% \\
\quad model & 0.5\% \\
\quad context and procedure & 0.1\% \\
\quad model $\times$ context and procedure & 0.5\% \\
Value $\times$ configuration & 17.7\% \\
Run-to-run variation (residual) & 25.2\% \\
\midrule
Total & 100.0\% \\
\bottomrule
\end{tabular}
\caption{What explains whether a published value is reproduced. A verdict
records whether one run reproduced one published value: 16,564 verdicts on 624
values from all nine configurations, 74.8\% of them reproduced. The table
divides the differences between verdicts among four sources. A source's share
is how much of those differences disappears once that source is known: knowing
only which value a verdict concerns accounts for 56.0\% of them, knowing only
which configuration produced it for 1.1\%. Value $\times$ configuration is what
is particular to one configuration on one value. Run-to-run variation is what
remains once both are known: repeated runs of one configuration disagreeing on
one value. Each study's demographic rows are left out, as the scorer leaves them
out, and runs whose score was set to zero count with the verdicts they have. If
every value of those runs, and of runs that submitted nothing, is instead
counted as a miss, the configuration accounts for 4.7\% and the value for
47.0\%. Appendix~\ref{app:verdicts} gives the method.}
\label{tab:variance}
\end{table}

If discretion points are common in this work, three things should hold once
all three levers have been pulled (Section~\ref{sec:delegability}). The remaining
failures should depend more on the value being reproduced than on the
configuration reproducing it. Configurations should fail on the same values.
And determinacy, the agreement between repeated runs of one configuration,
should be low: those runs should disagree with each other. All three hold, as
the next three paragraphs show in turn. None of them makes a particular failure
discretionary; for that, a decision has to be checked against the definition,
which we do for two studies at the end of this subsection.

Figure~\ref{fig:verdicts} shows every verdict at once: down each column, the
nine configurations mostly share one colour. Table~\ref{tab:variance} puts
numbers on this: which value is being reproduced explains 56\% of the variance
in whether it is reproduced, and which configuration reproduces it 1.1\%. The
differences of Section~\ref{sec:layers} lie mostly in whether a run is credited
at all; on the values themselves they are small.

The configurations also fail on the same values. Twenty of the 624 values are
missed by every run of every configuration, and 239 are reproduced by every run.
What is particular to one configuration on one value explains a further 17.7\%
of the variance (Table~\ref{tab:variance}), well under the value's share. The
nine configurations also rank the eighteen studies by difficulty in close
agreement (Kendall's $W$ is 0.725, where 1 is perfect agreement), and
configurations that share a model agree no more than those that do not
(Appendix~\ref{app:verdicts}).

Repeated runs of one configuration, however, disagree. On 21\% of the pairs of
a value and a configuration, one run reproduces the value and another does not;
this run-to-run variation explains a quarter of the variance. The runs also
select different patients: two cohorts of one study built by the same
configuration overlap barely more than cohorts built by different
configurations (median Jaccard overlap 0.78, against 0.70 to 0.72; the
Jaccard overlap is the share of patients in either cohort that are in both).

\begin{figure}[t]
\centering
\includegraphics{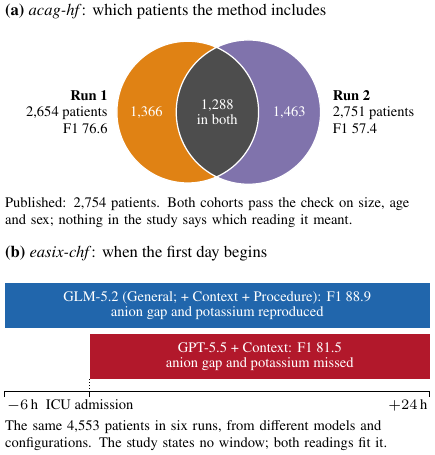}
\caption{Two decisions that meet the definition of discretion. \emph{(a)} Two
runs of GPT-5.5 + Context + Procedure on \emph{acag-hf} select cohorts of
nearly the published size that share under half of their patients; circle
areas are to scale. \emph{(b)} On \emph{easix-chf}, runs that submitted the same patients
take the first day to begin at different times. The GPT-5.5 + Context run
that starts it at ICU admission misses two laboratory values that GLM-5.2 runs
following the database's convention, six hours earlier, reproduce.}
\label{fig:cases}
\end{figure}

Two studies show decisions that meet the definition of discretion: each
alternative fits what the study states, and only the authors' unstated choice
picks one (Figure~\ref{fig:cases}). On \emph{acag-hf}, a study of anion gap and mortality in acute heart failure,
the choice is which
patients the method includes. Two runs of one configuration built cohorts of
2,654 and 2,751 patients against a published 2,754, both credited, yet they
share only 1,288 patients, and their tables score 76.6 and 57.4. Across all
credited runs on this study the cohorts fall into two such populations. Which
one a run selects leans on its model, so a model brings a default reading of
its own; but both readings pass every check the study's published numbers
allow. On \emph{easix-chf}, a study of an endothelial stress index in
congestive heart failure, the choice is when the first day begins, the open
choice drawn in Figure~\ref{fig:ladder}. The one run that started it at ICU
admission, from GPT-5.5 with the context, missed anion gap and potassium; runs
of GLM-5.2 that followed the database's convention, which starts six hours
earlier, matched both. Here that convention
is the one that reproduces the published values, but the study never states
it. Only the score tells
the two readings apart, and a person delegating real work does not have that
score.

%% file: sections/06_discussion.tex
\section{Discussion}
\label{sec:discussion}

\subsection{Are the Tasks Underspecified?}
\label{sec:underspecified}

Our tasks are underspecified, and deliberately so. Evaluations of expert work
often remove discretion by specifying the task fully, as GDPval
\citep{patwardhan2026gdpval} and PaperBench \citep{starace2025paperbench} do. A
fully specified evaluation, however, cannot measure something delegation
requires: what the agent does at the decisions the task leaves open.

Incomplete is what conditions are in real work. Whoever sets a task in a domain
states its conditions only in part, because the person carrying it out is
assumed to share the domain and to supply the rest. A published methods section
is a case in point: written for readers who share its conventions, it leaves
unstated exactly the conventions it assumes. Anthropic's guidance on context
engineering describes the same failure in a prompt that falsely assumes shared
context \citep{anthropic2025contexteng}.

Asking the person who delegates to state every condition therefore defeats the
purpose. Writing the conditions out is itself the expert work being handed
over, and someone asked to do it may fairly wonder what was left to delegate.
That is why our benchmark reproduces real published studies as their authors
wrote them, rather than tasks rewritten to be complete.

\subsection{Diminishing Competence Barriers}

Competence barriers are diminishing, from two sides: stronger models and
engineering. The General configurations already reproduce a large part of the
published values, and the strongest of them scores higher than any
configuration built on the two weaker models. Engineering helped some models and
hurt others. With both layers added, the weakest model's score still rises, the
middle one's is unchanged, and the strongest one's falls
(Table~\ref{tab:layers}). Three models are too few to call this a law, but it
echoes Anthropic's own advice on agent harnesses: every component encodes an
assumption about what the model cannot do on its own, and such assumptions go
stale as models improve \citep{anthropic2026harnessdesign}. As models keep
improving, competence barriers of this kind can be expected to keep shrinking.

Three practical consequences follow for anyone building a domain pipeline.
First, the context and procedure of a working pipeline should be measured
together with the model they run on, not carried forward as components. Second,
what can be checked by deterministic rules is worth compiling into the
procedure: our procedure's one such check, on cohort size, age and sex,
eventually brought every cohort that first failed it into band for one model.
Third, these gains are bounded by what the task leaves open: the less a task
asks of discretion, the more delegable it is. Narrow tasks with fully specified
objectives leave fewer choices open than long, open-ended work does, and the
choices that remain are the subject of the next subsection.

\subsection{Beyond Competence}

Discretion barriers have to be found before they can be dealt with, and nothing
in a run marks where a choice was made: a run picks a reading and carries on.
Repeated runs expose them. On \emph{acag-hf} and \emph{easix-chf}, the
decisions on which runs part ways meet the definition, and across the benchmark
runs of one configuration part ways often enough to locate such points value by
value (Section~\ref{sec:discretion}). Repeated execution has
been proposed as standard practice for agent-built analyses for this reason
\citep{cui2026sameprompt}.

What remains, in our reading, belongs to the task rather than to the agent.
Failures follow the value far more than the configuration, and the nine
configurations agree on which values and studies are hard
(Section~\ref{sec:discretion}). The open choices stay where they are
whichever model runs and whatever context and procedure are added, which is
what discretion points common to this kind of work would produce.

Settling a discretion point takes more than competence. Exercising discretion
has three parts. The first
is evaluating the alternatives, which is cognitive work and which agents
increasingly do well. The second is committing to one, which takes authority.
The third is answering for what follows, which is responsibility. Recent
accounts of delegation to AI agents put the second and third at the center:
\citet{tomasev2026delegation} define delegation as a transfer of authority,
responsibility and accountability along with the task. Our agents already
evaluate and commit without having been given that authority, so at these
points the question is not whether the agent can choose, but who is entitled to
choose and who answers for the choice.

A discretion barrier can be passed in two ways: by obtaining the choice from the
person with the authority to make it, or by obtaining that authority itself. A
grant of authority means accepting whatever the agent decides on its own
judgment, which expert work rarely allows. The workable direction is to obtain
the choice. That does not require a person standing by during execution: the
principles that settle likely discretion points can be stated when the task is
issued \citep{baum2026anticipatory}. What matters is the level at which a choice
is surfaced. Too low, and the expert is left reading SQL; too high, and the
answer gives the agent too little to act on. Surfaced well, the choice lets the
person with authority decide rather than reconstruct, in the role that
\citet{feng2025autonomylevels} call the approver.

\subsection{Limitations}

Our experiments cover eighteen published studies on a single database. The
scores will differ elsewhere, but we expect the two kinds of barrier to exist,
at least in principle, for most expert work. What produces them is not
particular to clinical research: expert tasks are written for readers who share
the field's conventions, and they leave open what such readers would settle
themselves (Section~\ref{sec:underspecified}).

Our benchmark is a simplified version of clinical research. Each task
reproduces a published study, so the published values give a reference to
score against. In open research tasks no such reference exists, and the person
who delegates the work does not know the answer either. Delivery and fidelity as
measured here therefore do not show how an agent fares on open research
tasks.

We did not exhaust the levers of competence. The procedure enforces a single
check, and every configuration that adds the procedure also includes the
context. A richer procedure, or a procedure without the context, would be a
different system and may behave differently.

We traced discretion points through case studies and located the rest only
through aggregate metrics used as proxy indicators. Building the right
scenarios, finding the right discretion prospectively while a run is under way
rather than retrospectively from its results, and asking at the right level of
abstraction is the direction this work points to.

%% file: sections/07_conclusion.tex
\section{Conclusion}
\label{sec:conclusion}

We asked what determines whether expert work can be delegated to an AI agent.
We studied the question on a task from clinical research: reconstructing the
group of patients included in a published study from a hospital database.

A model inside a general-purpose harness can already do much of this work, and
better models and engineering lower the competence barriers that remain,
though context and procedure written by a practitioner help or hurt depending
on the model. Discretion barriers are different. The same failures remain
across all nine configurations, and where we traced them they occur where the
study leaves a choice open. Settling such a choice takes someone with the
authority to make it and the responsibility for it.

Delegability is thus not an intrinsic property of an agent or of a task, but of
the relation among the agent's configuration, the task, and the person who
delegates it, who grants the authority and answers for the consequences.

We draw one inference from these results and state it as such. In our
experiments the General configurations were already substantially competent,
and the context and procedure we built paid off model by model. The larger
gain, we infer, lies in getting three things right. The first is the right scenario: work whose open
decisions are few, can be named when the task is issued, or are already fixed
by an institution's conventions. Such scenarios can be found, and they can also
be built, by organizing the work around the agent so that the decisions it will
need are stated as conventions before the work is handed over. The second is
the right discretion: finding, among the decisions a task leaves implicit, the
ones that change the result. The third is the right level of abstraction:
asking each of them in terms the person who delegates can settle without
redoing the work, neither the code the agent writes nor a question too general
to act on. The decisions are surfaced before the work is handed over, or at
points the person chose in advance, so the work itself still runs without a
decision at runtime. That, rather than more
competence, is what stands between increasingly capable agents and expert work
that can be handed to them.

%% file: sections/A_primer.tex
\twocolumn[{%
\SupplementTitle
\centering
\small
\begin{tabular}{@{}lcccc@{}}
\toprule
Variable & Total & T1 & T2 & T3 \\
 & $n=277$ & $n=92$ & $n=92$ & $n=93$ \\
\midrule
Sex, male, $n$ (\%) & 156 (56.3) & 54 (58.7) & 52 (56.5) & 50 (53.8) \\
Age (years) & 57.0 $\pm$ 17.7 & 57.8 $\pm$ 17.6 & 57.4 $\pm$ 17.6 & 55.8 $\pm$ 18.0 \\
WBC, $10^9$/L & 15.8 $\pm$ 8.3 & 10.3 $\pm$ 5.5 & 14.2 $\pm$ 4.6 & 22.8 $\pm$ 8.7 \\
Hemoglobin, g/dL & 11.0 $\pm$ 2.8 & 11.0 $\pm$ 2.7 & 11.1 $\pm$ 2.8 & 10.9 $\pm$ 2.8 \\
Glucose, mg/dL & 155.4 $\pm$ 92.8 & 158.6 $\pm$ 120.8 & 152.8 $\pm$ 75.6 & 154.9 $\pm$ 75.6 \\
Creatinine, mg/dL & 1.3 (0.8, 2.2) & 1.2 (0.8, 2.1) & 1.1 (0.7, 1.9) & 1.5 (0.8, 2.7) \\
\multicolumn{5}{@{}l}{\dots\ 35 more rows} \\
\bottomrule
\end{tabular}
\captionof{table}{What a study publishes: six of the 41 rows of the Table One
of one study in our benchmark \citep{study:piv-pancreatitis}, with the
whole-cohort column (Total) and one column per tertile of the study's exposure
index (T1 to T3). The scorer compares only the Total column.}
\label{tab:primer-tableone}
\vspace{1.5em}
}]

\section{A Primer: Cohorts and Table One}
\label{app:primer}

This appendix explains, for readers outside clinical research, the two objects
the benchmark is built on. Table~\ref{tab:primer-tableone} shows part of what
one study in the benchmark publishes, and Table~\ref{tab:primer-cohort} the
file an agent returns for it.

\paragraph{Cohort.} A retrospective cohort study selects from an existing
database the patients who meet its inclusion criteria, for example a diagnosis
at admission, a first ICU stay, an age limit and the availability of certain
measurements, and follows them to an outcome. The selected patients are the
study's \emph{cohort}. In our benchmark the agent rebuilds the cohort itself:
it returns a file with one row per patient or ICU stay, identified by the
database's own keys, with a column for every characteristic the study reports
(Table~\ref{tab:primer-cohort}).

\begin{table}[h]
\centering
\footnotesize
\setlength{\tabcolsep}{4pt}
\begin{tabular}{@{}lllrrl@{}}
\toprule
subject\_id & hadm\_id & stay\_id & age & wbc & \dots \\
\midrule
1000001 & 2000001 & 3000001 & 61 & 14.2 & \dots \\
1000002 & 2000002 & 3000002 & 48 & 9.8 & \dots \\
1000003 & 2000003 & 3000003 & 73 & 21.6 & \dots \\
1000004 & 2000004 & 3000004 & 55 & 12.4 & \dots \\
\multicolumn{6}{@{}l}{\dots\ 273 more rows} \\
\bottomrule
\end{tabular}
\caption{What the agent must hand back for the same study: its cohort, one row
per ICU stay, keyed by the database's patient, admission and stay identifiers,
with a column for every characteristic the table reports. The identifiers and
values shown are synthetic.}
\label{tab:primer-cohort}
\end{table}

\paragraph{Table One.} Almost every clinical paper opens its results with a
table summarizing the cohort's baseline characteristics: demographics, vital
signs, laboratory values, comorbidities and severity scores, each reported as
a mean (SD), a median [IQR] or a count (\%). Clinicians call it Table One.
Many studies also split the cohort into groups, for example by tertiles of an
exposure index, and report one column per group beside the whole-cohort column
(Table~\ref{tab:primer-tableone}). Our scorer compares the whole-cohort column
only (Section~\ref{sec:setting}).

\paragraph{The check, not the answer.} Table One is what one obtains by
summarizing the cohort file, so it can check an answer but does not give one.
Reproducing the table above means finding the right 277 patients among the
364,627 in the database. Because every submission is scored on the table
recomputed from its own rows, the agent may be shown the published table:
copying its numbers earns nothing. Table One tells the agent when it is wrong.
It does not tell it how to be right, and how to be right is what the study's
methods section leaves unwritten.

%% file: sections/A0_thresholds.tex
\section{Acceptance Thresholds}
\label{app:thresholds}

\begin{center}
\small
\setlength{\tabcolsep}{4pt}
\begin{tabular}{ll}
\toprule
Published summary & Test \\
\midrule
\multicolumn{2}{l}{\emph{Stage 1}, on cohort size, age and sex} \\
\addlinespace[1pt]
Cohort size    & less than 10\% from the published $N$ \\
Mean (SD)      & standardized mean difference $\leq 0.20$, \\
               & relative error $\leq 30\%$, and \\
               & SD ratio within $[0.5, 2.0]$ \\
Count (\%)     & Cohen's $h \leq 0.20$ and \\
               & relative error $\leq 30\%$ \\
Median [IQR]   & largest relative difference $< 30\%$ \\
\addlinespace
\multicolumn{2}{l}{\emph{Stage 2}, on every other published characteristic} \\
\addlinespace[1pt]
Mean (SD)      & standardized mean difference $\leq 0.10$, \\
               & relative error $\leq 15\%$, and \\
               & SD ratio within $[0.7, 1.4]$ \\
Count (\%)     & Cohen's $h \leq 0.10$ and \\
               & relative error $\leq 15\%$ \\
Median [IQR]   & largest relative difference $< 15\%$ \\
\bottomrule
\end{tabular}
\captionof{table}{What each stage requires. A submission failing any Stage~1
row has not rebuilt the study population and its Stage~2 score is set to zero;
a Stage~2 value is credited only where every test that applies to it passes.
Stage~2 is the tighter of the two, hence the smaller cutoffs: Stage~1 blocks a
cohort that has drifted materially, Stage~2 credits only a value that has not
drifted at all. The largest relative difference is taken over the median and
the two quartiles. A test applies only when the study reports the inputs it needs,
and a value no test applies to earns no credit. For a proportion, the relative-error test applies only once the two percentages
differ by at least half a point; smaller differences count as sampling noise.
The standardized mean difference is taken against the published SD. Beyond these
cutoffs, bootstrap and equivalence checks on the submitted values can withhold
Stage~2 credit from a value that passes them, and can credit a median that
misses the 15\% cutoff but stays under 30\% when an equivalence test shows it
matches the published value. A required Stage~1 characteristic that is missing or
untestable zeroes Stage~2 in the same way, and where a study publishes two rows
for one characteristic the worse decides it.}
\label{tab:thresholds}
\end{center}

\paragraph{The score.} For one run, let $P$ be the number of published
characteristics scored at Stage~2, $S$ the number the submission produces, and
$C$ the number credited. Precision is $C/S$, recall is $C/P$, and the run's
F1 is their harmonic mean, reported on a scale of 0 to 100; a run that produces
no characteristic scores zero, as does a run whose cohort fails Stage~1. A
configuration's score is the mean over the eighteen studies of the mean over
that study's three runs, so each study counts once however many characteristics
it reports, and intervals resample studies.

%% file: sections/A1_test_suite.tex
\section{Composition of the Benchmark}
\label{app:suite}

\begin{center}
\footnotesize
\setlength{\tabcolsep}{4pt}
\begin{tabular}{lrrlr}
\toprule
Study & Pub.\ $N$ & Chars. & Strata & Groups \\
\midrule
acag-cirrhosis & 2,826 & 37 & categorical & 2 \\
acag-hf & 2,754 & 50 & quantile & 3 \\
bar-sic & 4,244 & 38 & quantile & 3 \\
cmi-pah & 281 & 27 & quantile & 3 \\
easix-chf & 4,556 & 30 & quantile & 4 \\
epvs-saaki & 15,789 & 41 & categorical & 2 \\
hfrs-stroke & 1,702 & 32 & categorical & 2 \\
hgi-hemstroke & 1,175 & 44 & quantile & 3 \\
ibd-vte & 2,790 & 37 & categorical & 2 \\
lok-cad & 7,594 & 49 & quantile & 4 \\
npar-takotsubo & 201 & 61 & categorical & 2 \\
paofio2-arf-sepsis & 2,270 & 44 & categorical & 5 \\
piv-pancreatitis & 277 & 41 & quantile & 3 \\
ptar-gib & 1,557 & 39 & categorical & 2 \\
rpr-arf & 10,912 & 41 & quantile & 4 \\
sae-prediction & 3,156 & 17 & categorical & 2 \\
shr-strokesepsis & 3,018 & 27 & quantile & 4 \\
vasoactive-shock & 2,961 & 33 & quantile & 4 \\
\bottomrule
\end{tabular}
\captionof{table}{The benchmark. \emph{Chars.} counts the rows of the study's
Table One that the compiled specification records as variables, of which 627
across the benchmark are scored at Stage~2 once age and sex are removed; \emph{Strata} is how
the study divides its table, and \emph{Groups} how many columns that yields. Scoring uses the whole-cohort column only.}
\label{tab:suite}
\end{center}

Every study is a retrospective cohort analysis on the same critical-care
database, published with a baseline-characteristics table.
Table~\ref{tab:sources} gives each study's population and source.

\begin{center}
\footnotesize
\setlength{\tabcolsep}{3pt}
\begin{tabular}{@{}l>{\raggedright\arraybackslash}p{0.32\columnwidth}l@{}}
\toprule
Study & Population & Source \\
\midrule
acag-cirrhosis & Cirrhosis in the ICU & \citealt{study:acag-cirrhosis} \\
acag-hf & Acute heart failure in the ICU & \citealt{study:acag-hf} \\
bar-sic & Sepsis-induced coagulopathy & \citealt{study:bar-sic} \\
cmi-pah & Pulmonary hypertension & \citealt{study:cmi-pah} \\
easix-chf & Congestive heart failure & \citealt{study:easix-chf} \\
epvs-saaki & Sepsis-associated acute kidney injury & \citealt{study:epvs-saaki} \\
hfrs-stroke & Older adults with ischemic stroke & \citealt{study:hfrs-stroke} \\
hgi-hemstroke & Hemorrhagic stroke & \citealt{study:hgi-hemstroke} \\
ibd-vte & Inflammatory bowel disease & \citealt{study:ibd-vte} \\
lok-cad & Coronary artery disease & \citealt{study:lok-cad} \\
npar-takotsubo & Takotsubo syndrome & \citealt{study:npar-takotsubo} \\
paofio2-arf-sepsis & Sepsis with respiratory failure on invasive ventilation & \citealt{study:paofio2-arf-sepsis} \\
piv-pancreatitis & Acute pancreatitis & \citealt{study:piv-pancreatitis} \\
ptar-gib & Gastrointestinal bleeding & \citealt{study:ptar-gib} \\
rpr-arf & Acute respiratory failure & \citealt{study:rpr-arf} \\
sae-prediction & Older adults with sepsis & \citealt{study:sae-prediction} \\
shr-strokesepsis & Stroke & \citealt{study:shr-strokesepsis} \\
vasoactive-shock & Septic shock & \citealt{study:vasoactive-shock} \\
\bottomrule
\end{tabular}
\captionof{table}{The source study behind each benchmark task, with the
population it enrolls.}
\label{tab:sources}
\end{center}

\paragraph{Selection.} The benchmark was assembled by us and is not a sample
from any frame over the clinical literature. Twenty-five candidate studies were
screened, before any configuration was run and without reference to any score.
One was discarded because its cohort pools a second database. The other
discards all failed one question: is the published cohort reachable from the
method the paper itself states? Measuring what a paper's stated rule yields in
the database was allowed in answering it; selecting on how well any agent
scored was not. Six candidates failed. In one, the published cohort exceeds the
eligible population in the database; in another, the stated method does not
reproduce the paper's own cohort size. In a third, all of the reported
attrition falls on an exclusion that, by the paper's own criteria, removes no
one. A fourth needs criteria that structured records do not contain, and its
decisive selection step has no published count. In the last two, a faithful
build of the stated rule lands far from the published size: at 12,726 to
16,183 patients against 1,878, and at a starting population of 5,891 against
3,606. One study that fails the same test was kept on purpose:
\emph{piv-pancreatitis}, where a build that follows the database's standard
first-day convention, without looking at the target, reaches a cohort inside
the size band. The study set, the task inputs and the reporting specification
were then frozen, and no configuration received a revised task.

\paragraph{What varies across tasks.} The tasks differ along dimensions that
are visible before any agent runs. The unit of analysis is a patient, a
hospital admission or an ICU stay, so the handling of repeat episodes differs.
Populations range from diagnosis-defined cohorts to cohorts that also require a
treatment, ventilation or the availability of a laboratory value. Exposures
range from categorical events to derived ratios and multi-component indices.
And Table One rows span demographics, comorbidities, interventions, laboratory
values, severity scores and outcomes, each with its own source, time window
and aggregation.

Grouping is not scored: every study is scored on the whole-cohort column of
its Table One. Grouping still reaches the score through the cohort. When a
study's exposure requires a measurement to exist, patients without it are
excluded, so computing the exposure wrongly changes the population that both
scoring stages compare.

%% file: sections/A2_contrasts.tex
\section{Pairwise Contrasts}
\label{app:contrasts}

\begin{center}
\footnotesize
\setlength{\tabcolsep}{4pt}
\begin{tabular}{llrr}
\toprule
Configuration & Comparator & Gap & 95\% CI \\
\midrule
Opus-4.8 G & GPT-5.5 C & $+2.7$ & $[0.2, 5.3]$ \\
Opus-4.8 G & Opus-4.8 C & $+3.0$ & $[-0.9, 8.9]$ \\
Opus-4.8 G & GLM-5.2 C+P & $+7.1$ & $[4.4, 9.9]$ \\
Opus-4.8 G & Opus-4.8 C+P & $+10.4$ & $[4.4, 17.1]$ \\
Opus-4.8 G & GPT-5.5 C+P & $+12.4$ & $[7.7, 18.2]$ \\
Opus-4.8 G & GPT-5.5 G & $+13.1$ & $[6.8, 20.7]$ \\
Opus-4.8 G & GLM-5.2 G & $+16.1$ & $[8.8, 23.9]$ \\
Opus-4.8 G & GLM-5.2 C & $+36.7$ & $[25.8, 48.0]$ \\
\addlinespace
GPT-5.5 C & Opus-4.8 C & $+0.3$ & $[-3.1, 5.0]$ \\
GPT-5.5 C & GLM-5.2 C+P & $+4.3$ & $[0.6, 8.1]$ \\
GPT-5.5 C & Opus-4.8 C+P & $+7.7$ & $[2.3, 14.0]$ \\
GPT-5.5 C & GPT-5.5 C+P & $+9.7$ & $[5.3, 15.0]$ \\
GPT-5.5 C & GPT-5.5 G & $+10.4$ & $[5.6, 16.4]$ \\
GPT-5.5 C & GLM-5.2 G & $+13.3$ & $[6.6, 20.5]$ \\
GPT-5.5 C & GLM-5.2 C & $+34.0$ & $[24.0, 44.4]$ \\
\addlinespace
Opus-4.8 C & GLM-5.2 C+P & $+4.0$ & $[-2.6, 8.9]$ \\
Opus-4.8 C & Opus-4.8 C+P & $+7.4$ & $[0.7, 14.7]$ \\
Opus-4.8 C & GPT-5.5 C+P & $+9.4$ & $[4.9, 14.3]$ \\
Opus-4.8 C & GPT-5.5 G & $+10.1$ & $[4.3, 17.0]$ \\
Opus-4.8 C & GLM-5.2 G & $+13.0$ & $[7.0, 19.4]$ \\
Opus-4.8 C & GLM-5.2 C & $+33.6$ & $[23.0, 45.3]$ \\
\addlinespace
GLM-5.2 C+P & Opus-4.8 C+P & $+3.4$ & $[-2.4, 10.0]$ \\
GLM-5.2 C+P & GPT-5.5 C+P & $+5.4$ & $[1.4, 10.1]$ \\
GLM-5.2 C+P & GPT-5.5 G & $+6.1$ & $[-1.3, 14.9]$ \\
GLM-5.2 C+P & GLM-5.2 G & $+9.0$ & $[2.0, 16.9]$ \\
GLM-5.2 C+P & GLM-5.2 C & $+29.6$ & $[18.9, 41.6]$ \\
\addlinespace
Opus-4.8 C+P & GPT-5.5 C+P & $+2.0$ & $[-3.7, 6.9]$ \\
Opus-4.8 C+P & GPT-5.5 G & $+2.7$ & $[-4.3, 10.3]$ \\
Opus-4.8 C+P & GLM-5.2 G & $+5.7$ & $[-1.5, 12.5]$ \\
Opus-4.8 C+P & GLM-5.2 C & $+26.3$ & $[18.0, 34.9]$ \\
\addlinespace
GPT-5.5 C+P & GPT-5.5 G & $+0.7$ & $[-6.3, 8.5]$ \\
GPT-5.5 C+P & GLM-5.2 G & $+3.6$ & $[-2.9, 10.4]$ \\
GPT-5.5 C+P & GLM-5.2 C & $+24.2$ & $[14.0, 35.6]$ \\
\addlinespace
GPT-5.5 G & GLM-5.2 G & $+2.9$ & $[-7.3, 12.0]$ \\
GPT-5.5 G & GLM-5.2 C & $+23.5$ & $[11.5, 34.5]$ \\
\addlinespace
GLM-5.2 G & GLM-5.2 C & $+20.6$ & $[11.6, 31.9]$ \\
\bottomrule
\end{tabular}
\captionof{table}{Mean-F1 gaps between every pair of the nine configurations,
row minus comparator, with the higher-scoring configuration as the row and 95\%
intervals from resampling studies. \emph{G} is General, \emph{C} is + Context
and \emph{C+P} is + Context + Procedure. Only the nine same-model pairs hold the
model fixed; they repeat the gaps of Table~\ref{tab:layers}, with intervals from
this table's resampling that can differ from Table~\ref{tab:layers}'s by up to
0.2. Every other row varies the model, and with it possibly the harness.
Twenty-five of the thirty-six intervals exclude zero, seven of them among the
same-model pairs.}
\label{tab:pairwise}
\end{center}

%% file: sections/A5_per_study.tex
\section{Per-Study Scores}
\label{app:perstudy}

\begin{table*}[t]
\centering
\footnotesize
\setlength{\tabcolsep}{4pt}
\begin{tabular}{lrrrrrrrrr}
\toprule
& \multicolumn{3}{c}{GLM-5.2} & \multicolumn{3}{c}{GPT-5.5} & \multicolumn{3}{c}{Opus-4.8} \\
\cmidrule(lr){2-4} \cmidrule(lr){5-7} \cmidrule(l){8-10}
Study & G & C & C+P & G & C & C+P & G & C & C+P \\
\midrule
acag-cirrhosis & 91.7 & 82.4 & 83.3 & 80.4 & \textbf{93.5} & 77.8 & 89.8 & 88.9 & 90.7 \\
acag-hf & 51.8 & 36.2 & 58.8 & 64.8 & 71.6 & 65.2 & 72.3 & \textbf{75.9} & 67.4 \\
bar-sic & 54.9 & 39.2 & 59.8 & 73.2 & \textbf{81.2} & 40.2 & 80.4 & 77.5 & 41.2 \\
cmi-pah & 93.0 & 86.8 & 88.4 & 93.0 & 94.6 & 86.8 & \textbf{96.1} & 93.0 & 91.5 \\
easix-chf & 84.0 & 22.2 & 87.7 & 84.0 & 82.7 & 85.2 & 86.4 & 85.2 & \textbf{88.9} \\
epvs-saaki & 87.6 & 46.7 & 74.3 & 89.5 & \textbf{91.4} & 69.5 & 89.5 & \textbf{91.4} & 90.5 \\
hfrs-stroke & 48.9 & 24.4 & 70.0 & 72.0 & \textbf{79.1} & 76.3 & 77.8 & 74.4 & 70.0 \\
hgi-hemstroke & 93.0 & 83.7 & 86.0 & 83.7 & 88.3 & 85.3 & 89.9 & \textbf{93.8} & 92.2 \\
ibd-vte & 41.0 & 17.1 & 61.0 & 41.9 & 62.9 & 44.8 & \textbf{77.1} & 63.8 & 51.4 \\
lok-cad & 50.0 & 34.1 & 49.2 & 44.8 & 49.2 & 53.2 & \textbf{60.3} & 54.8 & 50.8 \\
npar-takotsubo & 72.4 & 66.6 & 71.2 & 67.3 & \textbf{79.3} & 67.8 & 71.3 & 74.7 & 74.7 \\
paofio2-arf-sepsis & 85.3 & 0.0 & 92.2 & 51.2 & 83.3 & 78.4 & 92.2 & \textbf{94.1} & 53.0 \\
piv-pancreatitis & 12.8 & 9.1 & 64.8 & 35.6 & 55.7 & 32.0 & \textbf{67.6} & 22.8 & 46.6 \\
ptar-gib & 57.9 & 28.1 & 82.5 & 81.3 & 87.7 & 83.3 & 87.7 & \textbf{89.5} & 58.8 \\
rpr-arf & \textbf{84.0} & 76.2 & 83.1 & 31.7 & 76.2 & 77.0 & 83.1 & 77.9 & 80.5 \\
sae-prediction & 47.9 & 50.0 & 70.8 & 75.0 & 75.0 & 66.7 & 77.1 & \textbf{81.2} & 77.1 \\
shr-strokesepsis & 82.7 & 61.3 & 86.7 & 93.3 & 93.3 & 89.3 & 94.7 & \textbf{96.0} & 93.3 \\
vasoactive-shock & 46.0 & 49.4 & 77.0 & 74.7 & 79.8 & 71.3 & 80.5 & \textbf{83.9} & 67.8 \\
\midrule
Mean & 65.8 & 45.2 & 74.8 & 68.8 & 79.2 & 69.4 & 81.9 & 78.8 & 71.5 \\
\bottomrule
\end{tabular}
\caption{Mean F1 of each configuration on each study, over its three runs; a
run whose cohort fails Stage~1, or that submits nothing, contributes zero, as in
the reported metric. \emph{G} is General, \emph{C} is + Context and \emph{C+P}
is + Context + Procedure. The best configuration on each study is in bold. The
last row reproduces the means of Table~\ref{tab:layers}; it is computed before
rounding, so it can differ by 0.1 from the mean of the rounded entries.}
\label{tab:perstudy}
\end{table*}

Table~\ref{tab:perstudy} breaks the means of Table~\ref{tab:layers} down by
study. No configuration is best everywhere: the best configuration differs from
study to study, and a configuration with the procedure is best on one study of
eighteen. The easy end is shared. On \emph{cmi-pah}, \emph{hgi-hemstroke} and
\emph{acag-cirrhosis} no configuration scores below 77.8, while
\emph{lok-cad} is the only study on which none reaches 61.

Single studies can reverse sharply. \emph{piv-pancreatitis} scores 12.8 for
GLM-5.2 General and 64.8 with both layers added, but 67.6 for Opus-4.8 General
and 22.8 with the context alone. \emph{paofio2-arf-sepsis} scores 0.0 for
GLM-5.2 with the context and 92.2 with both layers. The largest reversals come
from cohorts that fail Stage~1: all three runs of GLM-5.2 with the context on
\emph{paofio2-arf-sepsis}, and two of the three runs of Opus-4.8 with the
context on \emph{piv-pancreatitis}, are zeroed.

%% file: sections/A8_verdicts.tex
\section{Analysis of the Verdicts and Cohorts}
\label{app:verdicts}

This appendix describes how Table~\ref{tab:variance} and
Figure~\ref{fig:verdicts} are computed, and gives the agreement measures and
cohort comparisons behind Section~\ref{sec:discretion}.

\paragraph{Verdicts.} For every scored run, the scorer compares each published
Stage~2 value with the value recomputed from the run's rows
(Appendix~\ref{app:thresholds}). We code each comparison as a verdict: 1 if the
value is reproduced, 0 if it has drifted. Values the scorer could not test are
left out, as they are left out of F1, and so are each study's demographic rows
(the cohort size, age, sex and race), which the scorer keeps out of the F1
denominator; the first three are what Stage~1 checks. The nine configurations ran three times on
each of the eighteen studies, 486 runs in all. Five runs of + Context + Procedure
configurations stopped before producing a table and contribute no verdicts. The remaining 481
runs give 16,564 verdicts on 624 values, 74.8\% of them reproduced. Runs whose
score was set to zero at Stage~1 contribute the verdicts they have.

\paragraph{The model.} Let $y_{vcr}\in\{0,1\}$ be the verdict of run $r$ of
configuration $c$ on value $v$. A configuration pairs a model $m$ with the
levers $l$ added to it (General, + Context, + Context + Procedure), and each
value $v$ belongs to a study $s(v)$. We write the verdict as
\begin{equation}
y_{vcr} = \mu + \alpha_c + \beta_v + \gamma_{vc} + \varepsilon_{vcr},
\label{eq:verdicts}
\end{equation}
where $\mu$ is the overall rate of reproduction, $\alpha_c$ the effect of the
configuration, $\beta_v$ the effect of the value, $\gamma_{vc}$ what is
particular to configuration $c$ on value $v$, and $\varepsilon_{vcr}$ the
deviation of one run from its pair's mean. Each effect is split further:
\[
\begin{array}{rcl}
\alpha_c &=& a_m + b_l + (ab)_{ml},\\[2pt]
\beta_v &=& \sigma_{s(v)} + \delta_v,\\[2pt]
\gamma_{vc} &=& (\sigma a)_{s(v)m} + (\sigma b)_{s(v)l} + (\sigma ab)_{s(v)ml} + g_{vc},
\end{array}
\]
into the model ($a_m$), the levers ($b_l$) and their interaction; the study
($\sigma$) and the value within it ($\delta$); and the interactions of the
study with the configuration and of the value with the configuration beyond
them ($g$).

\paragraph{Estimation.} Every term is categorical and is coded by one indicator
column per level; the coefficients are estimated by ordinary least squares on
the 16,564 verdicts. Indicator coding has more columns than independent
parameters, so single coefficients are not unique (a constraint such as
sum-to-zero fixes them), but the fitted values, and with them every sum of
squares below, are. We fit four nested models in turn: $M_0$ with $\mu$ alone,
$M_1$ adding $\alpha$, $M_2$ adding $\beta$, and $M_3$ adding $\gamma$. Let
$\hat y^{(k)}$ be the fitted values of $M_k$,
$\mathrm{SS}_k=\sum(\hat y^{(k)}_{vcr}-\bar y)^2$ the sum of squares it
explains, and $\mathrm{SST}=\sum(y_{vcr}-\bar y)^2$ the total. The shares in
Table~\ref{tab:variance} are
\[
\begin{array}{rl}
\mbox{configuration} & \mathrm{SS}_1/\mathrm{SST} = 1.1\%,\\[2pt]
\mbox{value} & (\mathrm{SS}_2-\mathrm{SS}_1)/\mathrm{SST} = 56.0\%,\\[2pt]
\mbox{value}\times\mbox{configuration} & (\mathrm{SS}_3-\mathrm{SS}_2)/\mathrm{SST} = 17.7\%,\\[2pt]
\mbox{run-to-run} & (\mathrm{SST}-\mathrm{SS}_3)/\mathrm{SST} = 25.2\%.
\end{array}
\]
The sub-shares come from entering the sub-terms one at a time in the order
written above: model 0.5\%, levers 0.1\%, their interaction 0.5\%; study
7.9\%, value within study 48.1\%.

Two of the fits have closed forms. $M_1$ has one mean per configuration, so its
fitted value is the configuration's rate of reproduction $\bar y_c$, and
$\mathrm{SS}_1=\sum_c n_c(\bar y_c-\bar y)^2$, with $n_c$ the configuration's
number of verdicts. $M_3$ has one mean per value--configuration pair, so its
fitted value is that pair's rate $\bar y_{vc}$, and the run-to-run sum of
squares is $\sum(y_{vcr}-\bar y_{vc})^2$, the scatter of repeated runs around
their own pair's mean. If every pair had the same number of runs, $M_2$ and
$M_3$ would also give the familiar estimates $\hat\alpha_c=\bar y_c-\bar y$,
$\hat\beta_v=\bar y_v-\bar y$ and $\hat\gamma_{vc}=\bar y_{vc}-\bar y_v-\bar
y_c+\bar y$, and the order of entry would not matter. Most pairs have three
verdicts, so the design is close to this: entering the value before the
configuration changes the configuration's share to 1.0\% and no other share.

A factor with many levels explains some variance by chance alone. The
chance-corrected share
$\omega^2=(\mathrm{SS}-k\,\mathrm{MSE})/(\mathrm{SST}+\mathrm{MSE})$, where $k$
is the factor's number of levels minus one and $\mathrm{MSE}$ the run-to-run
sum of squares divided by its degrees of freedom, is 54.6\% for the value
alone and 1.1\% for the configuration alone.

\paragraph{Zeroed runs as misses.} The reported F1 gives a run zeroed at
Stage~1 no credit at all, and a run that produced no table none either. Counting
every value of those runs as a miss (16,737 verdicts), the value explains 47.0\%,
the configuration 4.7\% (model 1.8\%, levers 0.2\%, their interaction 2.6\%) and
the residual 29.1\%.

\paragraph{The figure.} Figure~\ref{fig:verdicts} shows, for each value and
configuration, the share of that configuration's runs whose verdict on the
value is 1. Values are ordered by their share over all runs. One
value--configuration pair has no verdicts and is drawn grey.

\paragraph{Agreement between configurations.} On the 623 values that all nine
configurations attempted, all nine reach the same majority verdict on 62\% of
the values; Fleiss' $\kappa$ on the majority verdicts, a chance-corrected
measure of agreement, is 0.60. Kendall's $W$ on the nine configurations'
rankings of the eighteen studies by mean F1 is 0.725, and 0.810 when zeroed runs
are scored on their tables; its p-value, from 10,000 permutations that shuffle
the study labels within each configuration, is $10^{-4}$. Agreement does not
follow a shared model: the median rank correlation between two configurations is
0.68 when they share a model, 0.68 when they share the levers, and 0.73 when
they share neither.

\paragraph{Agreement between runs.} Of the 5,582 value--configuration pairs with
at least two runs, the runs reach different verdicts on 1,192 (21\%). Cohorts
are compared by the Jaccard overlap of their patients, over credited cohorts of
the same study. Two cohorts built by the same configuration have a median
overlap of 0.78, and 20\% of such pairs fall below 0.5; cohorts built by
different configurations have a median overlap of 0.70 to 0.72.

\paragraph{Split populations.} Linking a study's credited cohorts whenever they
overlap by at least 0.5 (single linkage) splits three of the eighteen studies
into two populations: \emph{acag-hf}, \emph{piv-pancreatitis} and
\emph{vasoactive-shock}. The count depends on the threshold, from one study at
0.3 to ten at 0.7. On \emph{acag-hf} the larger population holds cohorts from
seven configurations and the smaller from three. In all three studies, which
population a cohort belongs to is associated with the model that built it
(Cram\'er's $V$ 0.63 to 0.68, permutation $p$ 0.002 to 0.025); with three studies
and few runs per population, these tests are descriptive.

\paragraph{Conventions.} On 74 of the 162 pairs of a configuration and a study,
the configuration's runs take first-day values from different sources in the
database, some from the table the database ships and some from raw
measurements. Compared within each study, such pairs do not score lower than
pairs whose runs agree on the source ($-1.5$ F1 on the tables, permutation
$p = 0.32$). What does predict lower table quality is a split in credit: where a
configuration has both zeroed and credited runs on a study, its tables score 7.3
points lower than other configurations' tables on that study ($p = 0.003$, 2,000
permutations within study).

%% file: sections/A3_locus.tex
\section{Where a Run Is Lost}
\label{app:locus}

\begin{center}
\small
\setlength{\tabcolsep}{4pt}
\begin{tabular}{llrr}
\toprule
Model & Configuration & No cohort & Zeroed \\
\midrule
GLM-5.2 & general & 0 & 8 \\
        & \quad + context & 0 & 20 \\
        & \quad + procedure & 0 & 0 \\
\addlinespace
GPT-5.5 & general & 0 & 1 \\
        & \quad + context & 0 & 0 \\
        & \quad + procedure & 1 & 0 \\
\addlinespace
Opus-4.8 & general & 0 & 0 \\
         & \quad + context & 0 & 2 \\
         & \quad + procedure & 4 & 0 \\
\bottomrule
\end{tabular}
\captionof{table}{The two ways a run is lost, out of the 54 each configuration ran, which
the main text's \emph{final} column totals without separating. \emph{No cohort}
counts runs that submitted nothing at all; \emph{Zeroed} counts submitted
cohorts the acceptance rule refused to credit. The reported metric scores both
as zero, and \emph{+ procedure} is + Context + Procedure. The General GPT-5.5
configuration's
single zero is a database timeout that emitted empty columns rather than a
cohort failure; database timeouts occur in 39 of that configuration's 54 runs, and the
five that shipped empty columns cost it about four and a half points on the
delivered tables the main text scores.}
\label{tab:locus}
\end{center}

The two columns are not interchangeable, though the reported metric treats them
alike. Only the procedure loses runs to the first, by refusing to submit a cohort it
could not bring into band; every other loss in the matrix is a cohort that was
submitted and then declined. GLM-5.2 supplies both extremes: staging the context
alone leaves twenty of its runs uncredited, two and a half times its General
rate, while the procedure leaves none. Opus-4.8 with both layers loses the most
runs outright, four, on the model that needs the gate least: under General it never
fails the acceptance rule at all.

%% file: sections/A6_procedure.tex
\section{The Procedure in Detail}
\label{app:procedure}

Section~\ref{sec:setting} describes the procedure in outline. This appendix
states what each of its three steps may and may not do, and how its checks send
work back.

\begin{center}
\footnotesize
\setlength{\tabcolsep}{3pt}
\begin{tabular}{@{}>{\raggedright\arraybackslash}p{0.17\columnwidth}
                >{\raggedright\arraybackslash}p{0.38\columnwidth}
                >{\raggedright\arraybackslash}p{0.38\columnwidth}@{}}
\toprule
Step & Produces & May not \\
\midrule
Build the cohort & the cohort's identifiers, what one row stands for and the
phrase in the study that supports it, and the demographics & compute other
variables; choose what a row stands for by how close its count comes to the
published size \\
\addlinespace
Extract the features & for each patient in the cohort, a value for every
required variable, or a recorded gap where the variable cannot be built &
change the cohort, which is fixed once accepted \\
\addlinespace
Assemble the table & the submitted table, joined from the outputs of the first
two steps & query the database \\
\bottomrule
\end{tabular}
\captionof{table}{The three steps of the procedure. Each runs as its own agent
session, with its own written rules.}
\label{tab:steps}
\end{center}

\paragraph{Checks and repair.} A check runs after each step, before the next
one starts. Only the check after the cohort step compares the work with the
study's published values: the cohort's size, age and sex, on the band of
Section~\ref{sec:setting}. The checks after feature extraction and assembly
concern structure and completeness, such as a value or a recorded gap for every
required variable and unique patient keys. A Table One value that differs from
the published one does not send a step back. A step whose check fails is sent
back with feedback that names the failed checks. The cohort and feature steps
may be repaired twice after their first attempt, and the assembly step once.
When the cohort step runs out of attempts, the run submits nothing.

\paragraph{Runs.} Every run, in every configuration, starts in a fresh
workspace with read-only access to the same database snapshot, and did not read
another run's output.

%% file: sections/A7_prompts.tex
\section{Prompts}
\label{app:prompts}

The prompts below are printed in full as the agents received them, with the
run-specific values (the system's label, the study, the session and run
identifiers, and the workspace path) shown as placeholders.

\paragraph{General and + Context.} Each of these configurations passes one
task prompt to its harness, the same for all three models apart from the label
and the run-specific values (Figures~\ref{fig:prompt-general}
and~\ref{fig:prompt-context}). The + Context prompt is the General prompt with
one added block, which points the agent to the context: the handbook and the
reference patterns of the skill packages, and the snapshot of validated query
code. The harness adds its own system instructions and tools around the task
prompt; we do not reproduce those.

\paragraph{+ Context + Procedure.} Each step of the procedure
(Appendix~\ref{app:procedure}) receives a system prompt, made of operating rules
shared by all steps followed by the step's own rules, and a user prompt built
from the study and from the accepted output of the earlier steps
(Figures~\ref{fig:prompt-cohort-system} to~\ref{fig:prompt-assembly-user}). A
repair attempt adds the latest check feedback to the step's user prompt
(Figures~\ref{fig:prompt-cohort-repair} to~\ref{fig:prompt-assembly-repair}).
The cohort step's prompt is rebuilt around the newest feedback, with earlier
attempts listed as a history; the feature step keeps its first prompt and
appends one continuation block; the assembly step receives one feedback block.
At run time the user and repair prompts mix Chinese and English. Their plates
are English translations, in which text that was already English is reproduced
verbatim.

\newcommand{\PromptPlate}[4]{%
  \begin{figure*}[p]
  \centering
  \includegraphics[page=#2,width=\textwidth,height=0.88\textheight,keepaspectratio]{figures/prompt_plates/#1}
  \caption{#3}
  #4
  \end{figure*}}
\newcommand{\PromptPlateCont}[3]{%
  \begin{figure*}[p]
  \centering
  \includegraphics[page=#2,width=\textwidth,height=0.88\textheight,keepaspectratio]{figures/prompt_plates/#1}
  \caption*{#3}
  \end{figure*}}

\PromptPlate{general_task}{1}{The task prompt of the General configurations
(part 1 of 2).}{\label{fig:prompt-general}}
\PromptPlateCont{general_task}{2}{Figure~\ref{fig:prompt-general}, part 2 of 2.}

\PromptPlate{context_task}{1}{The task prompt of the + Context configurations:
the General prompt with one added block, ``Knowledge inputs'' (part 1 of
2).}{\label{fig:prompt-context}}
\PromptPlateCont{context_task}{2}{Figure~\ref{fig:prompt-context}, part 2 of 2.}

\PromptPlate{cohort_system}{1}{Procedure, cohort step: system
prompt.}{\label{fig:prompt-cohort-system}}
\PromptPlate{cohort_user}{1}{Procedure, cohort step: user prompt (part 1 of
3).}{\label{fig:prompt-cohort-user}}
\PromptPlateCont{cohort_user}{2}{Figure~\ref{fig:prompt-cohort-user}, part 2 of 3.}
\PromptPlateCont{cohort_user}{3}{Figure~\ref{fig:prompt-cohort-user}, part 3 of 3.}

\PromptPlate{feature_system}{1}{Procedure, feature step: system
prompt.}{\label{fig:prompt-feature-system}}
\PromptPlate{feature_user}{1}{Procedure, feature step: user prompt (part 1 of
3).}{\label{fig:prompt-feature-user}}
\PromptPlateCont{feature_user}{2}{Figure~\ref{fig:prompt-feature-user}, part 2 of 3.}
\PromptPlateCont{feature_user}{3}{Figure~\ref{fig:prompt-feature-user}, part 3 of 3.}

\PromptPlate{assembly_system}{1}{Procedure, assembly step: system
prompt.}{\label{fig:prompt-assembly-system}}
\PromptPlate{assembly_user}{1}{Procedure, assembly step: user prompt (part 1 of
2).}{\label{fig:prompt-assembly-user}}
\PromptPlateCont{assembly_user}{2}{Figure~\ref{fig:prompt-assembly-user}, part 2 of 2.}

\PromptPlate{cohort_repair}{1}{Procedure, cohort step: the feedback sections of
a repair attempt.}{\label{fig:prompt-cohort-repair}}
\PromptPlate{feature_repair}{1}{Procedure, feature step: the continuation
block of a repair attempt.}{\label{fig:prompt-feature-repair}}
\PromptPlate{assembly_repair}{1}{Procedure, assembly step: the feedback block
of a repair attempt.}{\label{fig:prompt-assembly-repair}}

\clearpage

%% file: sections/A4_artifacts.tex
\section{Code and Data}
\label{app:artifacts}

The + Context + Procedure configuration is implemented in our codebase as the
Clinical Research Agent (CRA); in this paper it is nothing more than the context
layer and the procedure layer together. The prompts of every configuration are
printed in full in Appendix~\ref{app:prompts}, and the per-study scores of every
configuration are in Appendix~\ref{app:perstudy}.

We release the benchmark as the Clinical Study Reproduction Benchmark, in two
parts. The code, at \url{https://github.com/HKAI-Sci/clinical-study-reproduction-benchmark},
holds the scorer and the tools to prepare a task and score a submission. The
dataset, at \url{https://huggingface.co/datasets/HKAI-Sci/clinical-study-reproduction-benchmark},
holds the eighteen tasks, the published values they are scored against, with
attribution to each source article, the material the + Context configuration
received, and the sanitised logs of all 486 runs. The agent runtimes of the
three configurations are described in Appendices~\ref{app:procedure}
and~\ref{app:prompts} and are not released as code.